\pdfoutput=1
\documentclass[10pt,a4paper,twocolumn]{article}

\usepackage[a4paper,textwidth=158mm,textheight=225mm,columnsep=8mm,top=27mm]{geometry}
\usepackage{calc}
\usepackage{amssymb}
\usepackage{amstext}
\usepackage{amsmath}
\usepackage{amsthm}
\usepackage{pslatex}
\usepackage{apalike}
\usepackage[ruled,vlined,linesnumbered]{algorithm2e}
\usepackage[bottom]{footmisc}
\usepackage{graphicx}
\usepackage{textcomp}
\usepackage{xcolor}
\usepackage{booktabs}
\usepackage{tabularx}
\usepackage{url}
\usepackage[hypertexnames=false,hidelinks]{hyperref} 

\DontPrintSemicolon
\SetInd{0.3em}{0.7em}
\SetKwProg{Fn}{Function}{:}{end}

\newcommand{\orcid}[1]{\href{https://orcid.org/#1}{\includegraphics[width=0.3cm]{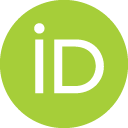}}}

\begin{document}

\begingroup
\renewcommand\thefootnote{\alph{footnote}}
\twocolumn[{%
\begin{center}
{\LARGE\bfseries FedInteract: Shapley Interactions Shape Learning Coalitions\\[2pt] in Federated Learning\footnotemark\par}
\vskip 18pt
{\large Manuel R{\"o}der$^{1,2}$\,\orcid{0009-0003-4907-3999}\footnotemark
\hspace{0.6em}and\hspace{0.4em} Frank-Michael Schleif$^{1}$\,\orcid{0000-0002-7539-1283}\footnotemark\par}
\vskip 6pt
{\small\itshape $^{1}$Technical University of Applied Sciences W{\"u}rzburg-Schweinfurt, W{\"u}rzburg, Germany\par
$^{2}$Bielefeld University, Bielefeld, Germany\par
\{manuel.roeder, frank-michael.schleif\}@thws.de\par}
\end{center}
\vskip 28pt
\noindent\begin{tabular}{@{}p{16mm}@{}p{\textwidth-16mm}@{}}
\small Keywords: & \small Federated Learning, Shapley Interactions, Coalition Formation, Data Heterogeneity.\\[6pt]
\small Abstract: & \small
Existing Shapley value-based Federated Learning (FL) methods assign each client a single contribution score, yet a client with limited individual utility can become highly valuable when paired with a complementary partner.
We propose \textsc{FedInteract}, to our knowledge the first FL method to form coalitions from Shapley Interaction Indices between clients.
\textsc{FedInteract} approximates $n$-th order Shapley Interaction Indices to quantify synergies and redundancies among subsets of up to $n$ clients, groups clients with strong positive interactions into learning coalitions, and aggregates updates hierarchically, first within coalitions to exploit complementarity, then across coalitions to preserve diversity.
Because it operates solely on the server-side aggregation step, it wraps any communicate-then-aggregate FL method at no additional communication cost.
Two server-side optimization routines, gradient pre-caching and client drift detection, reduce repeated interaction estimation to a fraction of its naive cost.
We formulate coalition formation for arbitrary-order interactions and instantiate and evaluate it at the 2nd (pairwise) order.
Experimental results across vision and language benchmarks under non-IID partitions show that \textsc{FedInteract} can accelerate model convergence and improve per-class performance balance, particularly under severe data heterogeneity, while reducing to the underlying server aggregation method when no positive interactions are found.
\end{tabular}
\vskip 30pt
}]
\footnotetext[1]{Extended version of the short paper accepted at the 16th International Conference on Pattern Recognition Applications and Methods (ICPRAM~2027).}
\footnotetext[2]{\url{https://orcid.org/0009-0003-4907-3999}}
\footnotetext[3]{\url{https://orcid.org/0000-0002-7539-1283}}
\endgroup
\setcounter{footnote}{0}

\section{\uppercase{Introduction}}
\label{sec:introduction}
Federated Learning (\textbf{FL}) enables multiple clients to collaboratively train a shared model by exchanging model updates while raw data stays on the clients, making it applicable to privacy-sensitive domains such as healthcare~\cite{feng2024flhealthcare}, finance~\cite{ardakani2023fedfinance}, and mobile computing~\cite{jiang2024flmobile}.
\begin{figure}[!t]
    \centering
    \includegraphics[width=1.0\columnwidth]{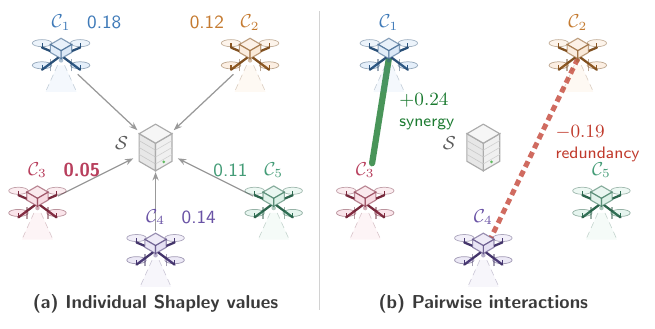}
    \caption{%
    Individual contributions vs.\ pairwise interactions among FL clients.
    Drones represent clients observing local data.
    (a)~Standard SV assign each client an
    individual contribution score, suggesting $\mathcal{C}_3$ is a low-value participant
    and $\mathcal{C}_2$, $\mathcal{C}_4$ are similarly useful.
    (b)~2nd-order SII reveal
    pairwise relationships: $\mathcal{C}_3$ is highly complementary to $\mathcal{C}_1$
    (green, $+0.24$), while $\mathcal{C}_2$ and $\mathcal{C}_4$ hold overlapping information
    (red, $-0.19$).
    Takeaway: Individual SV provide an incomplete picture;
    interaction indices expose synergies and redundancies
    invisible to first-order analysis.%
    }
    \label{fig:motivation}
\end{figure}
The standard aggregation algorithm, \textsc{FedAvg}~\cite{mcmahan2017}, computes a weighted average of client updates proportional to local dataset sizes, implicitly treating all client contributions as independent.
This assumption is problematic under data heterogeneity: when clients hold \textbf{non-IID}\footnote{non-independent and identically distributed} data, some hold redundant information while others are complementary, yet uniform aggregation cannot distinguish between the two.
Such heterogeneity is pervasive in practical FL settings~\cite{li2023surveyflhype,Kairouz2019AdvancesAO,ye2024heterogeneous}:
a medical consortium may include hospitals specializing in different conditions~\cite{dou2021federated}; a mobile keyboard prediction service encounters users with vastly different writing styles~\cite{hard2018federated}; an autonomous vehicle fleet spans geographical regions with distinct driving patterns~\cite{nguyen2022autonomous}.
These settings call for measuring both how much each client contributes and how clients interact with and complement each other.

As Figure~\ref{fig:motivation} illustrates, Shapley values~\cite{shapley1953value} (\textbf{SV}) assign each client an individual score that can obscure complementary or redundant relationships between clients.
Shapley Interaction Indices~\cite{grabisch99} (\textbf{SII}) quantify exactly these pairwise and higher-order effects.
In this work, we use them, to our knowledge for the first time, to measure interactions between FL clients and to form coalitions that improve aggregation under data heterogeneity.

\subsection{Background and Motivation}
\label{subsec:backgroundmotivation}
To mitigate non-IID degradation, recent work has applied SV from cooperative game theory to FL, computing individual client contribution scores to weight updates or guide client selection~\cite{sun2024,liu2022,tastan2024}.
These methods go beyond uniform averaging and assess each client's contribution.
However, they treat clients as independent players.
The SV assigns a single scalar to each client, measuring its average marginal contribution while discarding all information about how clients interact, and therefore ignores \emph{synergy} between clients.

For instance, two hospitals specializing in early-stage and advanced cases may each appear individually weak, yet together provide comprehensive coverage that substantially improves the global model; a contribution metric that captures such complementarity can group these two hospitals together.

The premise of our work is that clients \emph{interact}: their contributions depend on which other clients they are combined with.
Two clients with complementary data distributions can exhibit positive synergy, where their joint contribution exceeds the sum of their individual marginals.
Conversely, clients with redundant data may interfere with each other.
SII, originally developed in cooperative game theory, formalize these effects for arbitrary subsets of players.
A positive 2nd-order interaction index between clients $\mathcal{C}_i$ and $\mathcal{C}_j$ indicates that they are more valuable together than their individual scores suggest, while higher-order indices can potentially capture multi-client synergies beyond pairs.
Recent approximation methods~\cite{fumagalli2023,fumagalli2024} make computing these indices tractable in practice.

Building on these foundations, we develop a general framework based on $n$-th order SII for coalition formation in FL.
The framework computes pairwise Shapley interactions to identify complementary clients and groups those with strong positive interactions into coalitions.
Updates are aggregated hierarchically within coalitions to exploit synergies, and across coalitions to preserve diversity.
This coalition-aware aggregation aims to enable the FL system to discover and use the natural structure present in heterogeneous client data.

\subsection{Main Contributions}
\label{subsec:contributions}
Our main contributions are summarized as follows:
\begin{itemize}
    \item We propose \textsc{FedInteract}, to our knowledge the first FL method that
    estimates SII between clients from their model updates and uses them
    to form coalitions for aggregation.
    Whereas existing SV-based FL methods reduce each client to an
    individual contribution score, \textsc{FedInteract} forms learning
    coalitions from pairwise client interactions to exploit synergies
    between clients with complementary data. We cast coalition
    formation in a general $n$-th order formulation and instantiate and
    evaluate it at the 2nd (pairwise) order.
    \item We introduce a composable, server-side aggregation
    framework that approximates $n$-th order SII via an efficient
    estimator, groups synergistic clients into coalitions through
    adaptive threshold-based greedy pairing, and aggregates updates
    hierarchically within and across coalitions.
    Two optimization routines, gradient pre-caching and
    client drift detection, reduce repeated interaction estimation
    to a fraction of its naive cost.
    Because the framework operates solely on the aggregation step,
    it complements any FL method that follows the
    communicate-then-aggregate paradigm.
    \item We evaluate \textsc{FedInteract} on vision
    (Fashion-MNIST, CIFAR-10) and language (AG News) benchmarks
    under varying levels of data heterogeneity, showing
    accelerated convergence and improved per-class performance
    balance under severe non-IID conditions, and we characterize the
    regime in which the method helps so it can be applied selectively.
\end{itemize}

\section{\uppercase{Related Work}}
\label{sec:related_work}
\subsubsection*{Shapley Values in Federated Learning}
The SV~\cite{shapley1953value} has been widely adopted in FL for contribution assessment, incentive distribution, and client selection~\cite{yang2025rewarding}.
A central challenge is computational cost: exact SV computation requires evaluating all $2^N$ client subsets.
\textsc{GTG-Shapley}~\cite{liu2022} addresses this by reconstructing sub-models from cached gradient updates combined with guided Monte Carlo sampling and truncation.
\textsc{ShapleyFL}~\cite{sun2024} treats FL training as a sequence of cooperative games and uses a surrogate SV to adaptively weight client updates based on historical contributions.
Other methods use SV for client selection, where \textsc{S-FedAvg}~\cite{nagalapatti2021} and \textsc{GreedyFed}~\cite{singhal2024} greedily choose or weight participants likely to contribute most to convergence.
At a finer granularity, \textsc{ShapFed}~\cite{tastan2024} introduces class-specific SV, providing per-class insights into participant influence.
The \textsc{Federated Shapley Value}~\cite{wang2020} captures the impact of participation order by evaluating performance improvements sequentially.
Despite their differences, all these methods share a common property: they assign each client a single scalar score, treating clients as independent contributors to the global model.

\subsubsection*{Shapley Interaction Indices}
While SV quantify individual contributions, SII~\cite{grabisch99} extend this notion to groups of players, measuring the joint effect that a subset exerts beyond the sum of its members' individual effects.
Several interaction indices have been proposed with different axiomatic foundations.
The SII satisfies a recursive axiom linking higher-order interactions to lower-order ones, while \emph{n-Shapley values}~\cite{bordt2023fromshapley} (n-SII) aggregate SII values up to a maximum order $s_0$ to ensure efficiency.
The \emph{Shapley Taylor Interaction Index}~\cite{dhamdere2023} distributes interaction effects among top-order terms via a Taylor expansion, and \textsc{Faith-Shap}~\cite{tsai2023} identifies interactions as coefficients of the most faithful polynomial approximation to the value function.
On the computational side, \textsc{SHAP-IQ}~\cite{fumagalli2023} and \textsc{KernelSHAP-IQ}~\cite{fumagalli2024} provide efficient approximation frameworks for any-order interactions, making their computation tractable for practical problem sizes.
These methods have been applied primarily in the context of explainable AI for feature attribution; their use for coalition formation in FL is unexplored.

\begin{figure*}[!htb]
    \centering
    \includegraphics[width=\linewidth]{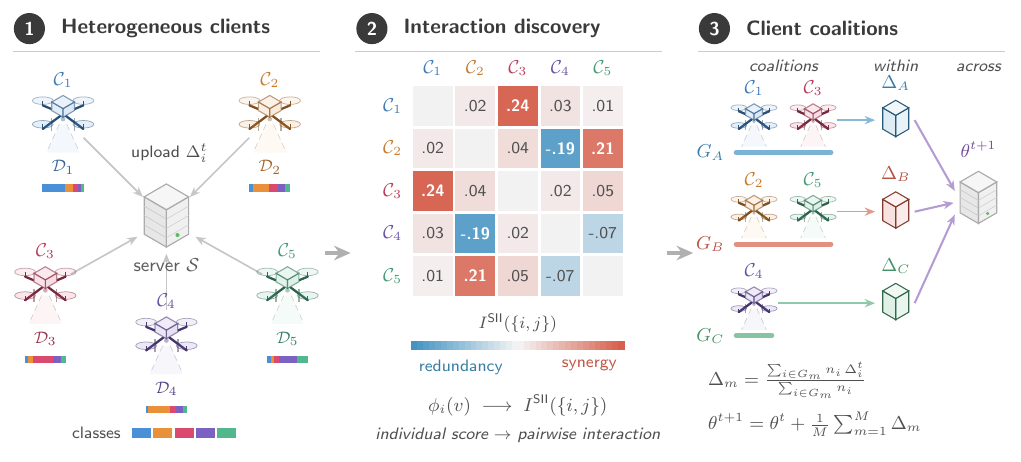}
    \caption{Overview of \textsc{FedInteract}.
    (1) Clients hold heterogeneous, non-IID local data shards and upload model updates $\Delta_i^t$ to the server $\mathcal{S}$.
    (2) The server approximates $n$-th order SII (here shown for $n=2$: pairwise indices $I^{\text{SII}}(\{i,j\})$). High positive values indicate synergistic data distributions between client pairs, which are then grouped into coalitions $G_A, G_B, G_C$.
    (3) Updates are aggregated within each coalition to form $\Delta_m$, then averaged across coalitions into the global model $\theta^{t+1}$.
    Takeaway: By augmenting standard aggregation with interaction-driven coalitions, \textsc{FedInteract} enables clients with complementary data distributions to collaborate more closely, improving global model quality under data heterogeneity.}
    \label{fig:fedshap_overview}
\end{figure*}
\subsubsection*{Heterogeneity, Clustering, and Personalization}
A parallel line of work mitigates non-IID degradation by modifying \emph{local} optimization or by restructuring \emph{which} clients are trained together.
\textsc{FedProx}~\cite{li2020fedprox} adds a proximal term that limits client drift, and \textsc{SCAFFOLD}~\cite{karimireddy2020scaffold} uses control variates to correct it; both act on the client update rule and leave server aggregation unchanged.
Clustered FL~\cite{sattler2021,ghosh2020clustered} partitions clients into groups that each train a separate model, while personalized FL such as \textsc{pFedMe}~\cite{t2020pfedme} delivers a separate model to each client.
These approaches are largely \emph{orthogonal} to \textsc{FedInteract}: the former operate on local optimization beneath the aggregation step, and the latter abandon a single shared model.
\textsc{FedInteract} instead reshapes server-side aggregation of a shared global model and can therefore be composed with drift-correcting local optimizers (Section~\ref{subsubsec:compatibility}); unlike static clustering, its coalitions are re-estimated from interaction values and dissolve to plain averaging when no positive interactions are found.

\subsubsection*{Research Gap}
Existing SV-based FL methods are restricted to first-order analysis: each client receives an individual contribution score. A Shapley group interaction index has been defined for vertical FL~\cite{wang2019measure}, but only as a theoretical assumption over feature groups; it is neither computed between clients nor used for aggregation. Coalitional FL~\cite{ota2022coalitional} forms coalitions from pairwise client synergy, measured as the accuracy gain of two clients in the same coalition, and trains a separate model per coalition. None of these methods quantifies client interactions with an axiomatic interaction index that accounts for the coalition context.
\textsc{FedInteract} closes this gap with a composable framework based on $n$-th order SII that augments any FL method with interaction-driven coalition formation, moving from individual scores to synergy-aware aggregation.

\section{\uppercase{Methodology}}
\label{sec:methodology}

We present \textsc{FedInteract}, a composable method that augments standard
FL aggregation with interaction-driven coalition formation,
as illustrated in Figure~\ref{fig:fedshap_overview}.
Section~\ref{subsec:preliminaries} formalizes the FL setting and cooperative game foundations.
Section~\ref{subsec:fedshapiq} describes the three core steps of \textsc{FedInteract}: computing pairwise SII, forming synergistic coalitions via greedy pairing, and performing hierarchical aggregation within and across coalitions.
Section~\ref{subsec:scope_scalability} discusses compatibility, higher-order extensions, and computational scalability.

\subsection{Preliminaries}
\label{subsec:preliminaries}

\subsubsection*{Federated Learning}
We consider a Horizontal Federated Learning~\cite{Kairouz2019AdvancesAO} (\textbf{HFL}) setting, where clients share the same feature space but hold disjoint sets of samples drawn from heterogeneous, non-IID local distributions.
Formally, we have $N$ participating clients $\{\mathcal{C}_1, \ldots, \mathcal{C}_N\}$, each maintaining a private local dataset $\mathcal{D}_i = \{(x_{i,j}, y_{i,j})\}_{j=1}^{n_i}$ of $n_i$ samples, where $x_{i,j} \in \mathbb{R}^d$ and $y_{i,j} \in \mathcal{Y}$. The clients collaboratively minimize the global objective
\begin{equation}
    F(\theta)
    = \sum_{i=1}^{N} \frac{n_i}{\sum_{k=1}^{N} n_k}\, F_i(\theta),
    \label{eq:global_obj}
\end{equation}
where $F_i(\theta) = \frac{1}{n_i}\sum_{j=1}^{n_i} \ell\!\left(f_\theta(x_{i,j}),\, y_{i,j}\right)$ is the local empirical risk and $\ell$ is a task-appropriate loss.
At each communication round $t$, every client $\mathcal{C}_i$ performs $E$ local epochs of minibatch gradient descent with learning rate $\eta$ on minibatches $\mathcal{B}_i \subseteq \mathcal{D}_i$ of size $B$, starting from the global model $\theta^t$ and producing the local model update $\Delta^t_i = \theta^{t,E}_i - \theta^t$, where $\theta^{t,E}_i$ denotes the local model after $E$ epochs.
Following common usage in SV-based FL~\cite{liu2022}, we refer to $\Delta^t_i$ as the client's gradient update.
Clients share only these updates with the server $\mathcal{S}$, which also holds a validation dataset $\mathcal{D}_v$ used to assess coalition utility.
Under non-IID distributions, this setting naturally lends itself to a cooperative game-theoretic formulation that captures client interactions beyond individual contributions.

\subsubsection*{Cooperative Games}
Let $[N] := \{1, \ldots, N\}$ denote the set of client indices.
A cooperative game is defined by the pair $([N], v)$, where the characteristic function $v : 2^{[N]} \to \mathbb{R}$ assigns a scalar utility to every coalition $S \subseteq [N]$.
By convention, the empty coalition has zero utility; we enforce this in our instantiation through the normalized function $v_0$ defined in Section~\ref{subsubsec:coalition_games}.
In the FL setting, $v$ quantifies the performance of a model trained on the data held by the members of $S$; the concrete instantiation is given in Section~\ref{subsubsec:coalition_games}.

\subsubsection*{Shapley Interaction Index}
The SV $\phi_i(v)$ quantifies each client's individual marginal contribution but cannot capture joint effects between clients.
The SII~\cite{grabisch99} extends SV to subsets of players, measuring synergies and redundancies between them.
For a pair $\{i, j\} \subseteq [N]$, the 2nd-order SII is defined as
\begin{equation}
    I^{\text{SII}}(\{i,j\})
    = \sum_{S \subseteq [N] \setminus \{i,j\}}
        m^{\text{SII}}_{2}(|S|)\;
        \delta^{v}_{S}(\{i,j\}),
    \label{eq:sii}
\end{equation}
where the SII weights are
$m^{\text{SII}}_{2}(|S|) = \frac{(N-|S|-2)!\;|S|!}{(N-1)!}$,
which sum to one over all $S \subseteq [N] \setminus \{i,j\}$, so that $I^{\text{SII}}(\{i,j\})$ is a weighted average of
the second-order discrete derivative
$\delta^{v}_{S}(\{i,j\})$, which measures the joint marginal effect of adding $\{i,j\}$ to coalition $S$:
\begin{equation}
    \begin{split}
    \delta^{v}_{S}(\{i,j\})
    = {} & v(S \cup \{i,j\}) - v(S \cup \{i\}) \\
    & - v(S \cup \{j\}) + v(S).
    \end{split}
    \label{eq:discrete_deriv}
\end{equation}
A positive value $I^{\text{SII}}(\{i,j\}) > 0$ indicates \emph{synergy}, i.e., the pair contributes more jointly than the sum of its individual marginals, while a negative one indicates \emph{redundancy}~\cite{grabisch99}.

\subsection{\textsc{FedInteract}}
\label{subsec:fedshapiq}

\subsubsection{Overview}
\label{subsubsec:fedshapiq_overview}
\textsc{FedInteract} operates as a three-step layer around the standard FL training loop, summarized in Algorithm~\ref{alg:main}.
Each communication round begins with clients performing local gradient updates and uploading $\Delta_i^t$ to the server $\mathcal{S}$.
The server approximates the pairwise ($n{=}2$) SII among all clients by evaluating coalition utilities on the held-out validation set $\mathcal{D}_v$ (Algorithm~\ref{alg:main}, line~\ref{line:interactions}).
From the resulting interaction matrix $\mathbf{I}$, clients with strong positive interactions are grouped into \emph{learning coalitions} (line~\ref{line:pairing}).
Model updates are then aggregated within each coalition to exploit intra-coalition complementarity, and combined across coalitions to preserve cross-coalition diversity, yielding the global update $\Delta^t$ and the model $\theta^{t+1}$ broadcast to all clients (line~\ref{line:aggregate}).
Algorithm~\ref{alg:main} shows the per-round variant; with gradient pre-caching (Section~\ref{subsec:scope_scalability}), lines~\ref{line:interactions}--\ref{line:pairing} are executed only once, at $t=0$, and the resulting partition is reused in all subsequent rounds.
The following subsections detail each step.

\begin{algorithm}[t]
\caption{\textsc{FedInteract}.}
\label{alg:main}
\footnotesize
\KwIn{$N$ clients $\{\mathcal{C}_1, \ldots, \mathcal{C}_N\}$ with local datasets $\{\mathcal{D}_1, \ldots, \mathcal{D}_N\}$, communication rounds $T$, local epochs $E$, SII estimation budget $K$, validation dataset $\mathcal{D}_v$ at server $\mathcal{S}$}
\KwOut{trained model $\theta^T$}
$\theta^0 \gets$ initialize randomly\;
$\mathcal{G} \gets \{\{1\}, \ldots, \{N\}\}$\;
\For{$t = 0, 1, \ldots, T-1$}{
    \ForEach{client $i \in [N]$ \textbf{in parallel}}{
        $\theta_i^{t,0} \gets \theta^t$\;
        \For{$e = 1, \ldots, E$}{
            $\theta_i^{t,e} \gets \theta_i^{t,e-1}$\;
            \ForEach{minibatch $\mathcal{B}_i \subseteq \mathcal{D}_i$}{
                $\theta_i^{t,e} \gets \theta_i^{t,e} - \eta \nabla F_i(\theta_i^{t,e}; \mathcal{B}_i)$\;
            }
        }
        $\Delta_i^t \gets \theta_i^{t,E} - \theta^t$\;
    }
    $\mathbf{I} \gets \textsc{ComputeInteractions}(\theta^t, \{\Delta_i^t\}, \mathcal{D}_v, K)$\; \label{line:interactions}
    $\mathcal{G} \gets \textsc{GreedyPairing}(\mathbf{I})$\; \label{line:pairing}
    \eIf{some $G_m \in \mathcal{G}$ has $|G_m| \geq 2$}{
        $\Delta^t \gets \textsc{HierarchicalAggregate}(\{\Delta_i^t\}, \mathcal{G})$\; \label{line:aggregate}
    }{
        $\Delta^t \gets \frac{\sum_{i=1}^N n_i \Delta_i^t}{\sum_{i=1}^N n_i}$ \tcp*{baseline}
    }
    $\theta^{t+1} \gets \theta^t + \Delta^t$\;
}
\Return{$\theta^T$}
\end{algorithm}

\subsubsection{Coalition Games for Federated Learning}
\label{subsubsec:coalition_games}
We instantiate the cooperative game $([N], v)$ for the HFL setting.
Given the current global model $\theta^t$ and local updates
$\{\Delta_i^t\}_{i \in S}$, the coalition model for a subset $S \subseteq [N]$ is constructed as
\begin{equation}
    \theta_S = \theta^t +
        \frac{\sum_{i \in S} n_i\, \Delta_i^t}{\sum_{i \in S} n_i},
    \label{eq:coalition_model}
\end{equation}
and the characteristic function is defined as
\begin{equation}
    v(S) =
    \begin{cases}
        \Phi\!\left(\mathcal{D}_v,\, \theta^t\right)
            & \text{if } S = \emptyset, \\[4pt]
        \Phi\!\left(\mathcal{D}_v,\, \theta_S \right)
            & \text{otherwise,}
    \end{cases}
    \label{eq:utility}
\end{equation}
where $\Phi(\mathcal{D}_v, \theta)$ denotes a scalar performance metric (e.g., accuracy) evaluated on $\mathcal{D}_v$.
The empty-coalition baseline $v(\emptyset) = \Phi(\mathcal{D}_v, \theta^t)$ anchors the utility to the current global model, ensuring that marginal contributions are measured relative to the round-$t$ performance.
Following convention, we employ the normalized characteristic function $v_0(S) = v(S) - v(\emptyset)$,
so that $v_0(\emptyset) = 0$ by construction.
This normalization leaves the interaction values unchanged: the discrete derivative in Equation~\eqref{eq:discrete_deriv} cancels any additive constant, so $I^{\text{SII}}$ is identical under $v$ and $v_0$.
Because coalition models \emph{average} client updates (Equation~\eqref{eq:coalition_model}), interaction values are generally nonzero even when clients do not complement each other; with summed updates, a utility linear in the update would yield zero interaction.
For example, with equal sample counts and a utility linear in the coalition update, $v_0(S) = \frac{1}{|S|}\sum_{k \in S} a_k$ with $a_k = v_0(\{k\})$, one obtains $I^{\text{SII}}(\{i,j\}) = \frac{\bar{a} - a_i - a_j}{N-1}$, where $\bar{a} = \frac{1}{N}\sum_{k=1}^{N} a_k$.
Positive values can therefore reflect genuine complementarity or below-average individual contributions; separating the two by subtracting this linear reference is left to future work.

Ideally, $v(S)$ would measure a model trained on the pooled data $\bigcup_{i \in S} \mathcal{D}_i$, which would require retraining a model for each of the $2^N$ possible coalitions and is computationally intractable.
Equations~\eqref{eq:coalition_model} and~\eqref{eq:utility} instead follow the gradient-reconstruction approach of \textsc{GTG-Shapley}~\cite{liu2022}: the coalition model is assembled from the already computed client updates $\Delta_i^t$ without retraining, reducing each coalition evaluation to a single forward pass on $\mathcal{D}_v$.
Algorithm~\ref{alg:interactions} implements this procedure: given the global model $\theta^t$, the client updates $\{\Delta_i^t\}$, and a budget $K$, we construct the symmetric pairwise interaction matrix $\mathbf{I} \in \mathbb{R}^{N \times N}$ with entries $\mathbf{I}_{ij} = I^{\text{SII}}(\{i,j\})$ for $i \neq j$ (diagonal unused), from which coalitions are derived.

\subsubsection{Client Pairing and Gradient Aggregation}
\label{subsec:pair_aggregate}

Given the interaction matrix $\mathbf{I}$ returned
by Algorithm~\ref{alg:interactions}, the server must determine how to group
clients into coalitions that exploit the discovered synergies.
Restricted to pairs, this is a maximum-weight matching problem on the graph
with edge weights $\mathbf{I}_{ij}$, which is solvable exactly in polynomial time
(e.g., $O(N^3)$ via Edmonds' blossom algorithm).
We adopt a simpler greedy approach: client pairs are sorted by interaction
strength in descending order, and pairs are greedily assigned to coalitions as
long as neither client has already been assigned.
This greedy matching attains at least half the weight of an optimal matching
over the admitted pairs.
To avoid forming coalitions on weak interactions, we apply an
adaptive threshold $\tau$ defined as a percentile of all positive pairwise
interaction values.
Since $\tau$ is computed relative to the observed distribution of interaction values in each round, it adapts to their scale: at percentile level $p$, only pairs in the top $(100-p)\%$ of positive interactions are admitted, regardless of the absolute magnitude of $\mathbf{I}$.
If no pair has a positive interaction, no pairs are formed.
The percentile level is a tunable parameter; values in the range $[50, 90]$ offer a trade-off between coalition coverage and selectivity, with higher values forming fewer but stronger coalitions.
Clients that do not meet the threshold, or whose most synergistic partner has
already been assigned, remain as singletons and participate in
cross-coalition aggregation on equal footing with paired groups.

Once coalitions $\mathcal{G} = \{G_1, \ldots, G_M\}$ with $M = |\mathcal{G}|$ are
formed, the server performs hierarchical aggregation in two tiers,
as detailed in Appendix~\ref{appendix:algorithms}.
In the first tier, updates are aggregated within each coalition
$G_m$ using a weighted average proportional to local dataset sizes,
producing a coalition-level update $\Delta_m$ that captures the complementary
information shared among synergistic clients.
In the second tier, the coalition-level updates are averaged uniformly across
the $M$ coalitions, $\Delta^t = \frac{1}{M}\sum_{m=1}^{M} \Delta_m$, so that each
coalition, whether a pair or a singleton, contributes equally to the global update.
The rationale is that synergistic clients should enter the global model as a
single, coherent joint update before being combined with dissimilar coalitions.
The uniform across-coalition weights are essential: weighting coalitions by their
total sample counts would make the two-tier average identical to flat
sample-weighted averaging for any partition, and coalition structure would have
no effect. With equal sample counts, each paired client receives weight $1/(2M)$
and each singleton $1/M$.
We evaluate this design empirically in Section~\ref{sec:experiments}.
When no pairs pass the threshold, all clients remain singletons and Algorithm~\ref{alg:main} falls back to the underlying FL aggregation scheme.
The algorithmic descriptions of the aggregation and pairing procedures are further outlined in Appendix~\ref{appendix:algorithms}.
\begin{algorithm}[t]
\caption{\textsc{ComputeInteractions}.}
\label{alg:interactions}
\footnotesize
\KwIn{base model $\theta^t$, client gradients $\{\Delta_i^t\}_{i=1}^N$, validation dataset $\mathcal{D}_v$, budget $K$, client sample counts $\{n_i\}_{i=1}^N$}
\KwOut{interaction matrix $\mathbf{I} \in \mathbb{R}^{N \times N}$}
\Fn{$v(\mathbf{C} \in \{0,1\}^{Z \times N})$}{
    $\text{values} \gets \text{zeros}(Z)$\;
    \For{$j = 1$ \KwTo $Z$}{
        $S_j \gets \{i : \mathbf{C}[j,i] = 1\}$\;
        \eIf{$|S_j| = 0$}{
            $\text{values}[j] \gets \Phi(\mathcal{D}_v, \theta^t)$\;
        }{
            $\Delta_{S_j} \gets \frac{\sum_{i \in S_j} n_i \Delta_i^t}{\sum_{i \in S_j} n_i}$\;
            $\theta_{S_j} \gets \theta^t + \Delta_{S_j}$\;
            $\text{values}[j] \gets \Phi(\mathcal{D}_v, \theta_{S_j})$\;
        }
    }
    \Return{$\text{values}$}
}
$A \gets \text{SHAPIQ}(N, s_0{=}2, \text{``SII''})$\;
$\mathbf{I} \gets A.\text{approximate}(K, v)$ \tcp*{$K$ evaluations}
\Return{$\mathbf{I}$}
\end{algorithm}

\subsection{Scope and Scalability}
\label{subsec:scope_scalability}
In the following, we address considerations relevant to the practical deployment of \textsc{FedInteract}: compatibility with existing FL methods, the server-side validation requirement, extension to higher-order coalitions, and computational scalability.

\subsubsection{Compatibility with Existing FL Methods}\label{subsubsec:compatibility}
Because \textsc{FedInteract} operates exclusively on the server-side
aggregation step, it is orthogonal to improvements in local client optimization.
Any FL method that follows the standard \emph{communicate-then-aggregate} protocol, where clients submit per-round model updates
$\Delta_i^t$ and the server produces a weighted combination, can
serve as the underlying optimization scheme.
These approaches remain fully compatible, as their server-side aggregation follows the same weighted-average structure;
the sole requirement is that clients produce per-round weight deltas $\Delta_i^t = \theta^{t,E}_i - \theta^t$ amenable to weighted averaging.

\subsubsection{Server-Side Validation Data}\label{subsubsec:valdata}
\textsc{FedInteract} estimates coalition utility on a small server-held validation set $\mathcal{D}_v$.
This requirement is shared by the broader SV-based FL literature, where a server reference set is the standard instrument for contribution assessment~\cite{liu2022,sun2024,wang2020}.
Importantly, $\mathcal{D}_v$ is used \emph{only} to score already-aggregated updates and never for training, so no client raw data is centralized: a small public or proxy dataset drawn from the task domain suffices, and in our experiments $\mathcal{D}_v$ contains just 1{,}000 samples.
Where even proxy data is unavailable, the characteristic function can in principle be replaced by a data-free utility (e.g., update-agreement surrogates); we leave this extension to future work.

\subsubsection{Extension to Higher-Order Coalitions}
The coalition-formation framework of \textsc{FedInteract} is stated for arbitrary $n$-th order SII, but we treat this generality as a conceptual scaffold and restrict both our instantiation and empirical evaluation to the 2nd (pairwise) order; we do not claim empirical benefits beyond pairs.
In principle, higher-order interactions capture more complex multi-client synergies that pairwise analysis misses, for instance, a triplet of clients whose joint contribution exceeds what any pairwise analysis would predict.
In practice, however, the candidate coalition space grows as $\sum_{s=2}^{s_0} \binom{N}{s}$, and assigning clients to disjoint coalitions becomes a weighted set-packing problem, which is NP-hard for $s_0 \geq 3$; moreover, the sampling budget $K$ required for reliable estimation grows with interaction order.

\subsubsection{Practical Efficiency}
The primary computational bottleneck is the repeated evaluation of the interaction matrix $\mathbf{I}$ at each communication round $t$.
We introduce two server-side optimization routines to address this cost (see Appendix~\ref{subsec:optimizations} for details).
\emph{Gradient pre-caching} exploits the observation that the relative interaction structure among clients is largely stable across rounds, allowing the server to compute $\mathbf{I}$ once from surrogate gradients at $t=0$ and freeze the coalition partition for all subsequent rounds.
For non-stationary settings, a \emph{drift-aware} variant monitors gradient cosine distances and triggers recomputation only when significant directional shifts are detected.
Together, these reduce the interaction estimation cost from $K \cdot T$ coalition evaluations (naive per-round recomputation) to either a single batch of $K$ evaluations (pre-caching) or a small number of recomputation events triggered by gradient drift.
The per-round overhead is thus dominated by the underlying aggregation step.

\section{\uppercase{Experiments}}\label{sec:experiments}
We evaluate \textsc{FedInteract} on benchmark datasets from computer vision and natural language processing under controlled data heterogeneity.
All results are averaged over three random seeds.
\begin{table*}[t]
    \small
\centering
\caption{Convergence speed of \textsc{FedAvg} (Base.) and \textsc{FedInteract} (Ours): communication rounds until the test accuracy first reaches 60\%, 80\%, and 90\% of the final test accuracy. Rounds are means over three seeds. Bold marks fewer rounds.}
\label{tab:convergence_speed_vision}
\setlength{\tabcolsep}{4pt}
\begin{tabular}{ll r rrl rrl rrl}
\toprule
       &        &    & \multicolumn{3}{c}{60\% target}
                      & \multicolumn{3}{c}{80\% target}
                      & \multicolumn{3}{c}{90\% target} \\
Dataset & $\alpha$ & $N$
       & Base. & Ours & \%
       & Base. & Ours & \%
       & Base. & Ours & \% \\
\midrule
Fashion-MNIST
  & $0.1$ & 10
    &  6 &  6 & (+0\%)
    & 16 & \textbf{13} & (+19\%)
    & 34 & \textbf{24} & (+29\%) \\
  &       & 20
    & \textbf{3} &  4 & (-33\%)
    & 11 & 11 & (+0\%)
    & \textbf{23} & 24 & (-4\%) \\
\cmidrule(lr){3-12}
  & $0.5$ & 10
    &  3 &  3 & (+0\%)
    & 10 & \textbf{7} & (+30\%)
    & 23 & \textbf{16} & (+30\%) \\
  &       & 20
    &  2 &  2 & (+0\%)
    &  8 & \textbf{7} & (+12\%)
    & 22 & \textbf{20} & (+9\%) \\
\cmidrule(lr){3-12}
  & $1.0$ & 10
    & \textbf{2} &  3 & (-50\%)
    & 10 & \textbf{7} & (+30\%)
    & 26 & \textbf{14} & (+46\%) \\
  &       & 20
    &  2 &  2 & (+0\%)
    &  9 & \textbf{6} & (+33\%)
    & 21 & \textbf{17} & (+19\%) \\
\midrule
CIFAR-10
  & $0.1$ & 10
    & 14 & \textbf{4} & (+71\%)
    & 26 & \textbf{20} & (+23\%)
    & 58 & \textbf{30} & (+48\%) \\
  &       & 20
    & 20 & \textbf{11} & (+45\%)
    & 34 & \textbf{21} & (+38\%)
    & 50 & \textbf{32} & (+36\%) \\
\cmidrule(lr){3-12}
  & $0.5$ & 10
    &  7 &  7 & (+0\%)
    & \textbf{13} & 15 & (-15\%)
    & \textbf{18} & 23 & (-28\%) \\
  &       & 20
    & 10 & \textbf{8} & (+20\%)
    & 20 & \textbf{18} & (+10\%)
    & 33 & \textbf{31} & (+6\%) \\
\cmidrule(lr){3-12}
  & $1.0$ & 10
    &  5 &  5 & (+0\%)
    & \textbf{12} & 13 & (-8\%)
    & \textbf{18} & 19 & (-6\%) \\
  &       & 20
    &  7 & \textbf{6} & (+14\%)
    & \textbf{12} & 15 & (-25\%)
    & \textbf{22} & 25 & (-14\%) \\
\midrule
AG News
  & $0.1$ & 10
    &  17 &  \textbf{13} & (+24\%)
    & 20 & \textbf{18} & (+11\%)
    & 26 & \textbf{23} & (+13\%) \\
  &       & 20
    & 44 &  \textbf{36} & (+22\%)
    & 64 & \textbf{52} & (+23\%)
    & 75 & \textbf{70} & (+7\%) \\
\cmidrule(lr){3-12}
  & $0.5$ & 10
    & \textbf{19} &  22 & (-16\%)
    & \textbf{23} & 35 & (-52\%)
    & \textbf{29} & 42 & (-45\%) \\
  &       & 20
    &  48 &  \textbf{37} & (+23\%)
    &  57 & \textbf{46} & (+19\%)
    & 67 & \textbf{58} & (+13\%) \\
\cmidrule(lr){3-12}
  & $1.0$ & 10
    & 16 &  16 & (+0\%)
    & \textbf{20} & 21 & (-5\%)
    & \textbf{24} & 26 & (-8\%) \\
  &       & 20
    &  48 &  \textbf{44} & (+8\%)
    &  \textbf{55} & 56 & (-2\%)
    & \textbf{62} & 66 & (-6\%) \\
\bottomrule
\end{tabular}
\end{table*}
\subsection{Experimental Setup}\label{sec:setup}
\subsubsection*{Datasets}
We conduct experiments on three benchmark datasets: Fashion-MNIST~\cite{xiao2017fashionmnist} (10 classes, $28{\times}28$ grayscale), CIFAR-10~\cite{krizhevsky2009learning} (10 classes, $32{\times}32$ color), and AG News~\cite{zhang2015character} (4-class text classification, 120{,}000 training samples).
Data heterogeneity is controlled via the Dirichlet distribution~\cite{hsu2019measuringeffectsnonidenticaldata,li_fl2021} with concentration parameter $\alpha \in \{0.1, 0.5, 1.0\}$, where smaller $\alpha$ produces stronger non-IID partitions.
We simulate FL environments with $N \in \{10, 20\}$ clients; for Fashion-MNIST and CIFAR-10, each client holds 500 samples.
We reserve 1{,}000 test samples as the server-side validation set $\mathcal{D}_v$ for evaluating the characteristic function $v(S)$ (Equation~\eqref{eq:utility}); the remaining test data forms the held-out evaluation set.

\subsubsection*{Baseline and Evaluation Protocol}
We employ \textsc{FedAvg} as the baseline and evaluate the effect of augmenting it with \textsc{FedInteract}'s coalition formation and hierarchical aggregation.
Both configurations share identical model architectures, learning rates, and local training procedures and differ only in the server-side aggregation strategy.\footnote{\textsc{FedInteract} is equally applicable to other eligible FL methods; see Section~\ref{subsubsec:compatibility}.}
This isolates the contribution of interaction-driven coalition formation from confounding differences in local optimization.
Client-side heterogeneity methods such as \textsc{FedProx} and \textsc{SCAFFOLD} modify precisely the local optimization that we hold fixed and operate \emph{beneath} the aggregation step (Section~\ref{subsubsec:compatibility}); treating them as alternatives would therefore conflate two orthogonal contributions, whereas our protocol measures only the effect of replacing flat averaging with coalition-aware aggregation, which any such method can subsequently be stacked upon.

\subsubsection*{Hyperparameters}
We largely follow the optimization settings of prior work~\cite{chen2024confusionresistant} for the vision tasks, using a larger learning rate for CIFAR-10.
All models are optimized with cross-entropy loss using $E = 5$ local epochs and batch size $B = 100$.
Learning rates are $\eta = 2 \times 10^{-4}$ for Fashion-MNIST and $\eta = 1 \times 10^{-2}$ for CIFAR-10.
For AG News, we use a FastText classifier~\cite{joulin2017bag} with a hidden dimension of 100, a vocabulary of 10{,}000 tokens, and a maximum sequence length of 200, optimized with SGD ($\eta = 1 \times 10^{-2}$, momentum 0.9, weight decay $10^{-4}$, gradient clipping at norm 1.0).
All federated experiments run for $T = 100$ communication rounds with full client participation.
For the SII estimation, we use the \textsc{SHAP-IQ} approximator~\cite{fumagalli2023} with a sampling budget of $K = 2^{10}$ coalition evaluations.
For $N{=}10$, this budget equals the total number of coalitions $2^{10}$, so every coalition is evaluated and the interaction values are exact; for $N{=}20$, it covers about $0.1\%$ of the $2^{20}$ coalitions.
The coalition threshold $\tau$ is set at the 75th percentile of positive pairwise interaction values.
We deliberately hold $K$ and $\tau$ fixed across all datasets, heterogeneity levels, and federation sizes; the reported gains are thus obtained without any per-setting tuning of the two principal hyperparameters.
Detailed model architectures are provided in Appendix~\ref{appendix:architectures}.
Experiments were conducted on a compute cluster equipped with an Intel Xeon Silver 4208 CPU (32 cores) and four NVIDIA Tesla V100 GPUs (32\,GB).
Compared with the \textsc{FedAvg} baseline, \textsc{FedInteract} additionally performs the interaction estimation, which amounts to $K = 2^{10}$ coalition forward passes on the $1{,}000$-sample validation set $\mathcal{D}_v$ per estimation round. All reported results use gradient pre-caching (Appendix~\ref{subsec:optimizations}), so this cost is incurred only once at $t{=}0$ and the coalition partition is fixed for all $T$ rounds, reducing the amortized per-round overhead to that of \textsc{FedAvg}.

\subsubsection*{Evaluation Metrics}
We measure convergence speed as the number of communication rounds a method needs to first reach 60\%, 80\%, and 90\% of the final test accuracy of the \textsc{FedAvg} baseline in the same seed, so that both methods are compared against the same absolute target.
To assess per-class performance balance, we report macro-averaged AUPRC on the test set over all communication rounds.

\begin{figure*}[!t]
    \centering
    \includegraphics[width=0.7\textwidth]{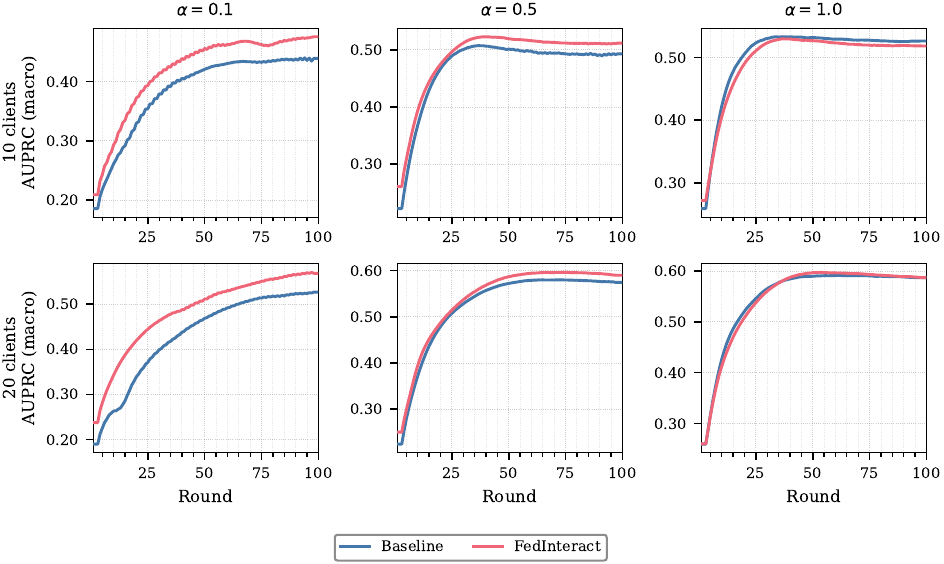}
    \caption{Macro AUPRC on CIFAR-10 over 100 communication rounds.
    Columns vary the Dirichlet concentration $\alpha$;
    rows the number of clients $N$.
    \textsc{FedInteract} reaches near-final performance up to 20 rounds earlier than the baseline, with the largest gains under severe heterogeneity ($\alpha{=}0.1$).}
    \label{fig:auprc_curve_cifar10}
\end{figure*}
\section{\uppercase{Results and Discussion}}
\label{sec:results}
We evaluate \textsc{FedInteract} in terms of convergence speed, per-class performance balance, and how coalition structure relates to data heterogeneity.

\subsection{Main Findings}
\label{subsec:findings}
\noindent\textbf{Interaction-driven coalitions accelerate convergence, with the largest gains under severe data heterogeneity on CIFAR-10 and AG News.}
Table~\ref{tab:convergence_speed_vision} reports communication rounds to reach 60\%, 80\%, and 90\% of the baseline's final test accuracy.
The strongest speedups occur at $\alpha{=}0.1$: on CIFAR-10 with $N{=}10$, \textsc{FedInteract} reaches the 60\% milestone in 4 rounds versus 14 for the baseline (+71\%) and the 90\% milestone in 30 versus 58 rounds (+48\%).
With $N{=}20$ clients the gains persist (+45\% at 60\%, +36\% at 90\%), showing that the method scales to larger federations without losing its advantage.
Fashion-MNIST departs from this trend: at the 90\% target ($N{=}10$), speedups are larger at $\alpha{=}0.5$ (+30\%) and $\alpha{=}1.0$ (+46\%) than at $\alpha{=}0.1$ (+29\%), and at $\alpha{=}0.1$ with $N{=}20$ there is no speedup.
On AG News, convergence accelerates by up to 24\% ($\alpha{=}0.1$, $N{=}10$), suggesting that the interaction signal captures complementarity in the gradient space beyond the vision domain.

The accuracy target at which gains appear differs across datasets.
On CIFAR-10 and AG News at $\alpha{=}0.1$, the largest speedups already occur at the 60\% target (e.g., +71\% and +24\% for $N{=}10$), indicating that coalitions mainly accelerate the early phase of training, consistent with the early AUPRC gap in Figure~\ref{fig:auprc_curve_cifar10}.
On Fashion-MNIST, both methods reach the 60\% target within 2--6 rounds, leaving little room for a speedup, and gains appear only at the 80\% and 90\% targets.
A plausible mechanism is that conflicting, class-specific updates from heterogeneous clients partially cancel under flat averaging, whereas coalition-based aggregation lets complementary clients contribute a coherent joint signal before competing with dissimilar groups.

\begin{figure}[!t]
    \centering
    \includegraphics[width=\linewidth]{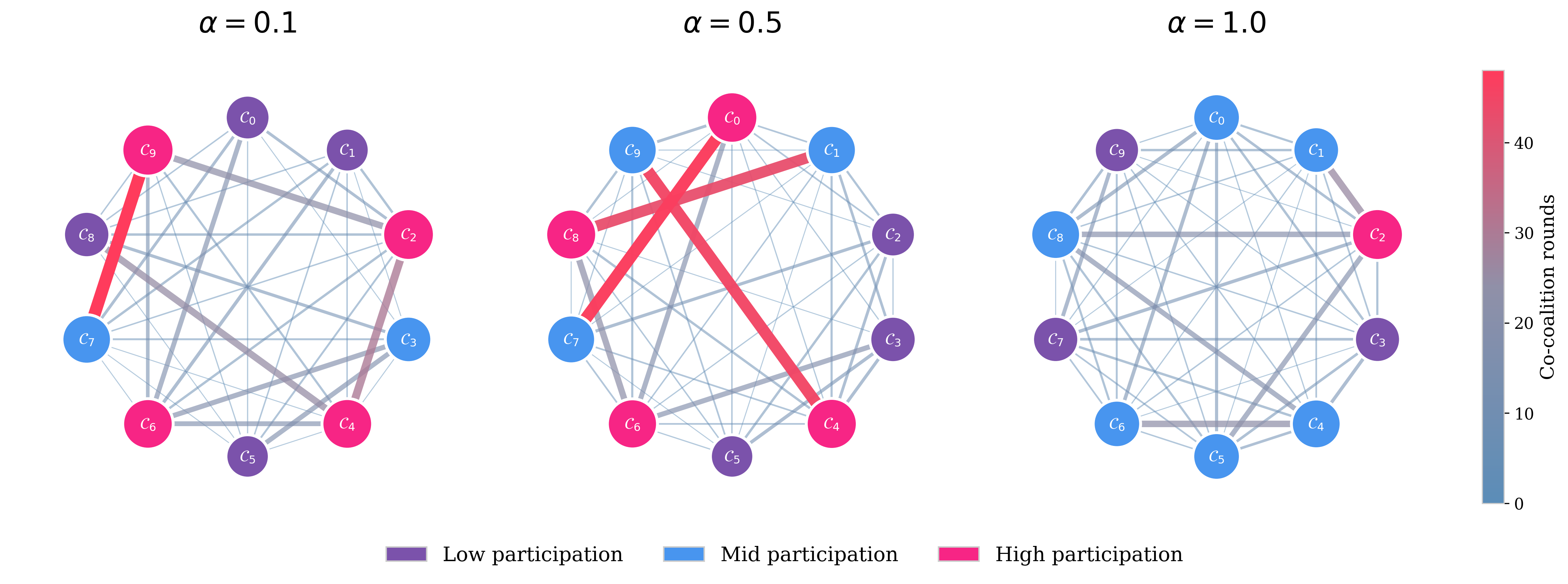}
    \caption{Client coalition networks for CIFAR-10 across Dirichlet concentrations $\alpha \in \{0.1, 0.5, 1.0\}$.  Edges encode pairwise co-coalition frequency; nodes represent FL clients.
    Takeaway: At $\alpha{=}0.1$, the interaction estimator identifies
    a sparse set of high-weight complementary pairs, producing the largest gains.
    As $\alpha$ increases, interaction values become homogeneous,
    coalition structure becomes diffuse, and the advantage over the baseline disappears,
    confirming that the signal is most discriminative when non-IID.}
    \label{fig:coaltion_graph_cifar10}
\end{figure}

At mild heterogeneity ($\alpha{\geq}0.5$), coalitions can slow convergence on CIFAR-10 and AG News, in some cases substantially (e.g., $-28\%$ on CIFAR-10 and $-45\%$ on AG News at the 90\% target, $N{=}10$).
This occurs because near-IID data offers little complementarity to exploit, and the restricted aggregation neighborhood reduces effective sample diversity.
At $\alpha{=}0.5$, these slowdowns disappear at $N{=}20$, where even mild heterogeneity provides sufficient pairwise variation for the interaction estimator to identify useful structure (Figure~\ref{fig:coaltion_graph_cifar10}); at $\alpha{=}1.0$, they persist on CIFAR-10 ($-25\%$ and $-14\%$ at the 80\% and 90\% targets) and, to a lesser extent, on AG News.

Crucially, this boundary can be detected: the same interaction matrix that drives coalition formation also reveals when little synergy exists, as its positive values become small and homogeneous (Figure~\ref{fig:coaltion_graph_cifar10}). The dispersion of positive interaction values is therefore a no-cost diagnostic, computed from quantities the method already produces, for deciding whether to engage coalitions in a given deployment. Because the percentile threshold is relative, it still admits the top quartile of positive pairs when dispersion is low; \textsc{FedInteract} reverts to the underlying aggregator automatically only when no positive interactions are found. The recommended use is therefore to enable coalitions under suspected strong heterogeneity or high dispersion, and otherwise to use the underlying aggregator directly. This makes the negative regime an explicitly characterized operating condition.

\noindent\textbf{Coalition-based aggregation can improve per-class performance balance.}
Figure~\ref{fig:auprc_curve_cifar10} shows that under $\alpha{=}0.1$, \textsc{FedInteract} reaches near-final AUPRC up to 20 rounds earlier than the baseline.
Under Dirichlet sampling with low $\alpha$, most samples of a given class concentrate on one or two clients, so that class-specific gradient directions are sparse across the client pool.
In standard \textsc{FedAvg}, these signals are averaged with updates from clients that hold little or no data for that class, effectively diluting minority-class gradients.
By grouping clients whose class distributions complement each other, intra-coalition aggregation produces updates that are balanced across more classes before they enter the global average, reducing destructive interference between conflicting per-class gradients.
This mechanism is reflected in the AUPRC curves: at $\alpha{=}0.1$, the gap between \textsc{FedInteract} and the baseline opens in the early rounds, when class-level gradient conflict is most severe, and persists ($N{=}10$) or narrows ($N{=}20$) as both methods approach convergence.
As $\alpha$ increases toward IID, per-class data is already spread more evenly across clients, leaving less room for coalitions to improve class balance; the AUPRC gap shrinks accordingly, and at $\alpha{=}1.0$ the baseline is marginally ahead.
We report this as a \emph{performance-balance} effect and make no fairness guarantee: \textsc{FedInteract} optimizes utility by grouping complementary clients, and the observed macro-AUPRC gains are a byproduct of preserving minority-class gradients that flat averaging would dilute. Whether interaction-driven coalitions help or harm group-level fairness criteria depends on the data distribution and is beyond the scope of this work; we therefore report macro-AUPRC purely as a per-class performance indicator and make no claim about fairness in the formal sense.

\noindent\textbf{Coalition structures confirm that Shapley Interaction Indices are most informative under non-IID conditions.}
Figure~\ref{fig:coaltion_graph_cifar10} visualizes the coalition frequency graphs for CIFAR-10 across $\alpha \in \{0.1, 0.5, 1.0\}$.
At $\alpha{=}0.1$, the graph exhibits a sparse topology with a small number of high-weight edges.
This indicates that under strong non-IID conditions, only a few client pairs produce large positive interaction values, corresponding to clients whose label distributions are genuinely complementary.
Sparse coalitions are effective because they concentrate aggregation on the few pairs where synergy is strongest, so complementary gradients are not diluted across the full client pool.
At $\alpha{=}0.5$, the graph becomes denser and a handful of dominant partnerships emerge, yet most clients also participate in weaker secondary pairings.
The interaction signal remains informative enough to produce the convergence and AUPRC improvements reported in Figure~\ref{fig:auprc_curve_cifar10}, though the gains are smaller than in the $\alpha{=}0.1$ regime.
At $\alpha{=}1.0$, edges are distributed near-uniformly across client pairs and no dominant coalitions form, reflecting a flat, uninformative interaction matrix.
In this regime, pairwise interaction values are small and homogeneous because client data distributions overlap substantially, leaving little complementarity for the estimator to detect.
Consequently, the method provides no benefit over the baseline on CIFAR-10 at $\alpha{=}1.0$ and partly slows convergence, consistent with Table~\ref{tab:convergence_speed_vision}.
Together, the three regimes show that incorporating SII into federated aggregation produces a discriminative signal in the non-IID settings that degrade standard FL.

\subsection{Limitations}
\label{subsec:limitations}
We instantiate and validate \textsc{FedInteract} at the 2nd (pairwise) order; the same framework extends to higher-order interactions as a natural next step.
As a server-side aggregation layer, it reduces to the underlying aggregator when no positive interactions are found and inherits its behavior in that regime; because the pairing threshold is relative, weak but positive interactions still form coalitions, which can slow convergence under mild heterogeneity.
\textsc{FedInteract} further assumes full, cooperative participation; when clients strategically withhold updates under resource constraints and their strategies evolve over time~\cite{roeder2026evolution}, coalitions formed at $t{=}0$ become stale and require re-estimation, e.g., via the drift-aware variant.
Like the broader SV-based FL literature, the method uses a small server-side validation set $\mathcal{D}_v$ (Section~\ref{subsubsec:valdata}), a mild and standard requirement that a public or proxy set satisfies.

\section{\uppercase{Conclusion}}
\label{sec:conclusion}
We introduced \textsc{FedInteract}, to our knowledge the first framework to form client coalitions in Federated Learning from Shapley Interactions between clients, providing a composable server-side layer that augments any FL method following the communicate-then-aggregate paradigm with interaction-driven coalition formation.
Experimental results on vision and language benchmarks show that \textsc{FedInteract} can accelerate convergence and improve per-class performance balance, particularly under severe data heterogeneity, while reverting to the underlying aggregator when no positive interactions are found.
By shifting FL from individual contribution assessment to synergy-aware aggregation, \textsc{FedInteract} demonstrates that pairwise interaction structure is a practical and underexploited signal for improving collaborative learning under data heterogeneity.
\textbf{Future work} includes extending the empirical evaluation to higher-order interactions, evaluating additional baseline algorithms, establishing formal convergence guarantees for coalition-based aggregation, and systematically assessing the proposed optimization routines across varying federation sizes and non-stationarity regimes.

\section*{\uppercase{Acknowledgements}}
This work was funded in part by the European Regional Development Fund (ERDF) under grant FKZ:2404-003-1.2 (EU-EFRE GREEN-INNO), and in part by the Bavarian HighTech Agenda, specifically via the W{\"u}rzburg Center for Artificial Intelligence (CAIRO) and the ProPere THWS program.

\bibliographystyle{apalike}
{\small
\bibliography{bibliography}}

\section*{\uppercase{Appendix}}
\renewcommand{\thesubsection}{\Alph{subsection}}
\setcounter{subsection}{0}

\subsection{Notation}
\label{appendix:notation}
Table~\ref{tab:notation} summarizes the paper's notation.

\begin{table}[!ht]
\centering
\caption{Main paper notation summary.}
\label{tab:notation}
\small
\begin{tabular}{lp{0.6\columnwidth}}
\toprule
\textbf{Symbol} & \textbf{Description} \\
\midrule
$N$ & total num. of participating clients\\
$\mathcal{S}, \mathcal{C}_i$ & server $\mathcal{S}$, client $\mathcal{C}_i$, $i = 1, \ldots, N$\\
$\mathcal{D}_i$ & local dataset on client $\mathcal{C}_i$\\
$x_{i,j}, y_{i,j}$ & $j$-th observation and label from $\mathcal{D}_i$\\
$n_i$ & num. of samples in $\mathcal{D}_i$ \\
$\theta$ & model parameters\\
$F(\theta), F_i(\theta)$ & global and local empirical risk\\
$\mathcal{D}_v$ & validation dataset at server $\mathcal{S}$\\
$\Phi(\mathcal{D}_v, \theta)$ & performance metric on validation data\\
$T, t$ & num. of communication rounds, round index\\
$E, \eta, B$ & local epochs, learning rate, batch size\\
$\mathcal{B}_i$ & minibatch drawn from $\mathcal{D}_i$\\
$\Delta_i^t, \Delta^t$ & client update, global update in round $t$\\
$\alpha$ & Dirichlet concentration parameter\\
\midrule
$[N]$ & set of client indices $\{1, \ldots, N\}$\\
$S \subseteq [N]$ & coalition (subset of clients)\\
$v: 2^{[N]} \to \mathbb{R}$ & characteristic function (coalition utility)\\
$v_0(S)$ & normalized characteristic function\\
$\theta_S$ & coalition model of $S$ (Equation~\eqref{eq:coalition_model})\\
$\phi_i(v)$ & Shapley value of client $\mathcal{C}_i$\\
\midrule
$s, s_0$ & interaction order, max. interaction order\\
 & ($s_0$ is the $n$ in ``$n$-th order SII'')\\
$m^{\text{SII}}_2(|S|)$ & 2nd-order SII weights\\
$\delta^v_S(\{i,j\})$ & 2nd-order discrete derivative\\
$I^{\text{SII}}(\{i,j\})$ & 2nd-order Shapley Interaction Index\\
\midrule
$\mathbf{I}$ & interaction matrix $\in \mathbb{R}^{N \times N}$\\
$K$ & sampling budget (num. of coalition evaluations)\\
$Z$ & num. of coalitions in an evaluation batch\\
$\mathbf{C}$ & binary coalition matrix $\in \{0,1\}^{Z \times N}$ \\
\midrule
$\mathcal{G}, M$ & set of coalitions $\{G_1, \ldots, G_M\}$, num. of coalitions\\
$G_m, \Delta_m$ & individual coalition, its aggregated update\\
$\mathcal{P}, p$ & positive pairwise interactions, percentile level\\
$\tau$ & pairing threshold ($p$-th percentile of $\mathcal{P}$)\\
\midrule
$\hat{\Delta}^0_i$ & surrogate update for gradient pre-caching\\
$d^t, \tau_d$ & gradient drift, drift threshold\\
$\rho, \beta$ & recompute period, EMA coefficient\\
\bottomrule
\end{tabular}
\end{table}

\subsection{Model Architectures}
\label{appendix:architectures}

Table~\ref{tab:arch_vision} summarizes the model architectures used in the vision experiments. Each convolution uses $5{\times}5$ kernels with valid padding and is followed by a ReLU activation and $2{\times}2$ max pooling.
The AG News text classification model is a FastText architecture consisting of an embedding layer (vocabulary size 10{,}000, embedding dimension 100, with padding index), followed by mean pooling over the sequence dimension, a fully connected hidden layer (100 units, ReLU activation), and a linear output layer (4 classes).
All vision model weights are initialized from $\mathcal{N}(0, 0.1)$ with biases set to 0.1; the text model uses Xavier uniform initialization with zero biases.

\begin{table}[!ht]
\centering
\caption{Model architectures for vision benchmarks.}
\label{tab:arch_vision}
\small
\begin{tabular}{lll}
\toprule
\textbf{Layer} & \textbf{Fashion-MNIST} & \textbf{CIFAR-10} \\
\midrule
Input & $28 \times 28 \times 1$ & $32 \times 32 \times 3$ \\
Conv1 + pool & 16 filters & 64 filters \\
Conv2 + pool & 32 filters & 64 filters \\
FC1 & 512 & 1600 \\
FC2 & 10 (output) & 512 \\
FC3 & -- & 10 (output) \\
\bottomrule
\end{tabular}
\end{table}

\subsection{Extended Algorithms}
\label{appendix:algorithms}
Algorithms~\ref{alg:agg} and~\ref{alg:grouping} provide the full
pseudo-code for the hierarchical aggregation and greedy pairing procedures of the main paper.
Algorithm~\ref{alg:agg} implements the two-tier hierarchical
aggregation: updates are first averaged within each coalition
$G_m$ weighted by local dataset sizes, then averaged uniformly across
coalitions; Algorithm~\ref{alg:main} invokes it only when at least one
pair has been formed and otherwise falls back to the underlying aggregation mechanism.

\begin{algorithm}[htb]
\caption{\textsc{HierarchicalAggregate}.}
\label{alg:agg}
\KwIn{Gradients $\{\Delta_i^t\}$, coalitions $\mathcal{G}$, sample counts $\{n_i\}$}
\KwOut{Global update $\Delta^t$}
\ForEach{coalition $G_m \in \mathcal{G}$}{
    $\Delta_m \gets \frac{\sum_{i \in G_m} n_i \Delta_i^t}{\sum_{i \in G_m} n_i}$\;
}
$\Delta^t \gets \frac{1}{|\mathcal{G}|}\sum_{m=1}^{|\mathcal{G}|} \Delta_m$ \tcp*{uniform}
\Return{$\Delta^t$}
\end{algorithm}

Algorithm~\ref{alg:grouping} formalizes the greedy pairing
strategy: an adaptive threshold $\tau$ is set at the $p$-th
percentile of positive interaction values, candidate pairs
exceeding $\tau$ are sorted by strength and greedily assigned
in a single pass, and unmatched clients are added as singletons.
If $\mathcal{P} = \emptyset$, no pairs are admitted and all clients remain singletons.

\begin{algorithm}[htb]
\caption{\textsc{GreedyPairing}.}
\label{alg:grouping}
\KwIn{Interaction matrix $\mathbf{I} \in \mathbb{R}^{N \times N}$, percentile $p=75$}
\KwOut{Coalitions $\mathcal{G} = \{G_1, G_2, \ldots, G_M\}$}
$\mathcal{P} \gets \{\mathbf{I}_{ij} : i < j, \mathbf{I}_{ij} > 0\}$\;
$\tau \gets \text{percentile}(\mathcal{P}, p)$ \tcp*{75th percentile}
$\text{pairs} \gets [(i,j, \mathbf{I}_{ij}) : i<j, \mathbf{I}_{ij} > \tau]$\;
Sort $\text{pairs}$ by $\mathbf{I}_{ij}$, descending\;
$\mathcal{G} \gets \emptyset$, $\text{assigned} \gets \emptyset$\;
\ForEach{$(i, j, \_)$ in $\text{pairs}$}{
    \If{$i \notin \text{assigned}$ \textbf{and} $j \notin \text{assigned}$}{
        $\mathcal{G} \gets \mathcal{G} \cup \{\{i,j\}\}$\;
        $\text{assigned} \gets \text{assigned} \cup \{i,j\}$\;
    }
}
\For{$i = 1$ \KwTo $N$}{
    \If{$i \notin \text{assigned}$}{
        $\mathcal{G} \gets \mathcal{G} \cup \{\{i\}\}$\;
    }
}
\Return{$\mathcal{G}$}
\end{algorithm}

\subsection{Optimization Routines}
\label{subsec:optimizations}
Both routines reduce the cost of evaluating the interaction matrix $\mathbf{I}$, which requires $K$ coalition utility evaluations on $\mathcal{D}_v$ for every set of client updates.

\subsubsection{Gradient Pre-Caching on the FL Server}
\label{subsubsec:gradient_precaching}
Our first optimization exploits the observation that, in stable FL environments, the \emph{relative} interaction structure among clients changes slowly across rounds: pairwise interactions reflect the complementarity of clients' underlying data partitions, a property largely invariant to the current state of the global model even as absolute gradient magnitudes evolve.
Building on this stability, \emph{gradient pre-caching} performs, at round $t=0$, a short simulated local training run for each client $i$ from a copy of $\theta^0$ on publicly available domain data held by the server, yielding surrogate gradients $\{\hat{\Delta}^0_i\}_{i=1}^N$ without accessing any client data.
The interaction matrix $\mathbf{I}$ is then computed once from $\{\hat{\Delta}^0_i\}$ and the resulting coalition grouping is frozen for all rounds, eliminating $K \cdot (T-1)$ coalition forward passes and reducing the amortized per-round cost to that of the underlying algorithm; the one-time cost is $N$ short server-side training runs plus a single run of \textsc{ComputeInteractions} (Algorithm~\ref{alg:interactions}), negligible over the training horizon.
This approximation is reliable when client distributions are stationary, as in standard HFL benchmarks; when distributions shift or clients join mid-training the cached grouping may become stale, which the next section addresses.

\subsubsection{Client Drift Detection}
\label{subsubsec:drift_detection}
For non-stationary environments where pre-caching's assumption fails, a lightweight signal detects when recomputation is needed.
We describe this variant for completeness; all reported experiments use pre-caching, and its evaluation is left to future work.
At each round $t \geq 1$ in the \emph{live} mode, the server evaluates a scalar drift $d^t$, the mean cosine distance between current and previous-round gradients across clients:
\begin{equation}
    d^t = \frac{1}{N} \sum_{i=1}^{N} \left(1 - \frac{\langle \Delta_i^t,\, \Delta^{t-1}_i \rangle}{\|\Delta_i^t\| \cdot \|\Delta^{t-1}_i\|}\right).
    \label{eq:drift_signal}
\end{equation}
Cosine distance is preferred over Euclidean because it is invariant to the gradient magnitude that decays as the model converges, isolating genuine directional shifts.
The interaction matrix $\mathbf{I}$ is recomputed at the cold-start round $t=0$, on a periodic schedule every $\rho$ rounds (guarding against slow drift below threshold), and whenever $d^t > \tau_d$ for a user-specified threshold $\tau_d$.
On a recompute, the server runs \textsc{ComputeInteractions} (Algorithm~\ref{alg:interactions}) on the live gradients to obtain $\mathbf{I}^{\text{new}}$, updates the estimate via an exponential moving average $\mathbf{I} \gets \beta\, \mathbf{I}^{\text{new}} + (1-\beta)\, \mathbf{I}$ with $\beta \in (0,1]$, which dampens per-round noise, and re-runs \textsc{GreedyPairing} on $\mathbf{I}$; otherwise it reuses $\mathcal{G}$ from the previous round at zero cost.

\end{document}